\DocumentMetadata{
  tagging=on,
  tagging-setup={math/setup=mathml-SE},
  pdfstandard=ua-2,
  lang=en-US
}
\documentclass[sigconf]{acmart}
\AtEndPreamble{\hypersetup{pdflang=en-US}}
\makeatletter
\AtBeginMaketitle{\let\@footnotetext@nolink\@footnotetext}
\AddToHook{cmd/@mkauthors@iii/before}{\tagpdfparaOff}
\AddToHook{cmd/@authorfont/before}{\tagpdfparaOn}
\makeatother

\copyrightyear{2027}
\acmYear{2027}
\setcopyright{cc}
\setcctype{by}
\acmConference[HRI '27]{Proceedings of the 2027 ACM/IEEE International Conference on Human-Robot Interaction}{March 08--12, 2027}{Santa Clara, CA, USA}
\acmBooktitle{Proceedings of the 2027 ACM/IEEE International Conference on Human-Robot Interaction (HRI '27), March 08--12, 2027, Santa Clara, CA, USA}
\acmDOI{10.1145/3833868.3874446}
\acmISBN{979-8-4007-2893-8/2027/03}

\usepackage{tabularx}
\newcolumntype{Y}{>{\raggedright\arraybackslash}X}
\makeatletter
\patchcmd{\@printtopmatter}{\noindent\ifcase}{\ifcase}%
  {}{\ClassError{acmart}{Unexpected title layout}{}}
\makeatother
\makeatletter
\patchcmd{\@mkbibcitation}{\@article@string\unskip, \ref{TotPages}}%
  {\@article@string\unskip, 10}%
  {}{\ClassError{acmart}{Unexpected citation layout}{}}
\makeatother

\begin{document}

\makeatletter
\let\ps@acmfirstpage\ps@firstpagestyle
\fancypagestyle{firstpagestyle}{%
  \ps@acmfirstpage
  \fancyhead[C]{\raisebox{20pt}[0pt][0pt]{\parbox{\textwidth}{%
    \centering\fontsize{12}{14}\selectfont\color{gray!50}
    This paper has been accepted for publication at the\\
    2027 ACM/IEEE International Conference on Human-Robot Interaction (HRI~'27).}}}%
  \fancyfoot[C]{\raisebox{-18pt}[0pt][0pt]{\parbox[t]{\textwidth}{%
    \centering\fontsize{9}{10.5}\selectfont\color{gray!50}
    \copyright~2027 Copyright held by the owner/author(s).
    This is the author's version of the work, licensed under a Creative Commons Attribution 4.0 International License.
    The definitive Version of Record will be published in \emph{Proceedings of the 2027 ACM/IEEE International
    Conference on Human-Robot Interaction (HRI~'27)}, https://doi.org/10.1145/3833868.3874446.}}}%
}
\makeatother

\title[A Quadrupedal Guide Robot for Multi-Floor Indoor Navigation]{A Quadrupedal Guide Robot for Multi-Floor Indoor Navigation with Blind and Low-Vision Users}

\author{Davide Plozza}
\authornote{Both authors contributed equally to this research.}
\orcid{0009-0002-1197-951X}
\email{davide.plozza@pbl.ee.ethz.ch}
\affiliation{%
  \institution{ETH Zurich}
  \city{Zurich}
  \country{Switzerland}
}

\author{Pietro Bonazzi}
\authornotemark[2]
\orcid{0009-0009-3970-3305}
\email{pietro.bonazzi@pbl.ee.ethz.ch}
\affiliation{%
  \institution{ETH Zurich}
  \city{Zurich}
  \country{Switzerland}
}

\author{Leonard Lochte-Holtgreven}
\orcid{0009-0008-5751-7584}
\email{lleonard@ethz.ch}
\affiliation{%
  \institution{ETH Zurich}
  \city{Zurich}
  \country{Switzerland}
}

\author{Alireza Darvishy}
\orcid{0000-0002-7402-5206}
\email{darvishy@ifi.uzh.ch}
\affiliation{%
  \institution{Zurich University of Applied Sciences}
  \city{Winterthur}
  \country{Switzerland}
}

\author{Michele Magno}
\orcid{0000-0003-0368-8923}
\email{michele.magno@pbl.ee.ethz.ch}
\affiliation{%
  \institution{ETH Zurich}
  \city{Zurich}
  \country{Switzerland}
}

\renewcommand{\shortauthors}{Davide Plozza, Pietro Bonazzi, Leonard Lochte-Holtgreven, Alireza Darvishy, \& Michele Magno}

\begin{abstract}

   Guide robots for blind and low-vision (BLV) travelers must do more than follow collision-free routes. When traversing a building requires actions the robot cannot perform, such as operating elevator controls, travel depends on handoffs between robot and user. We present a quadrupedal guide robot that accepts and confirms spoken destinations, plans routes through a mapped multi-floor building, physically guides users through a rigid handle, manages elevator entry, exit, and floor detection while the user operates the controls, and answers spoken questions about the scene.
   Speech, language, and vision processing run entirely onboard, so no audio or images leave the robot and, once a route has been obtained, guidance does not depend on network connectivity.
   In an occupied university building, 20 BLV participants completed all 60 prescribed navigation tasks, 44 without documented experimenter intervention. We classified the 28 interventions by type of assistance, system function, and route phase. Twenty-one occurred between elevator call and exit, and experimenters assisted in locating or operating an elevator button in 10 of 20 multi-floor tasks, although the robot identified the destination floor correctly in every transition. Participants reported a mean System Usability Scale score of 85.5 (SD 8.3). The findings demonstrate integrated multi-floor guidance while showing that user-operated infrastructure remains part of the system design problem, motivating explicit non-visual support for controls and coupled robot--user elevator maneuvers.
   Project page: \url{https://eth-pbl.github.io/quadruped-guide-robot/}.

\end{abstract}


\begin{teaserfigure}
  \tagstructbegin{tag=float}
  \centering
  \includegraphics[width=0.95\textwidth,alt={A traveler holds the quadruped's rigid handle. In the diagram, speech from the headset and images from the camera feed an onboard model that identifies destinations and answers scene questions. A state machine coordinates navigation and elevator travel. The robot uses lidar, inertial sensors, and a barometer to navigate. It requests a route before departure and prompts the traveler to press elevator buttons.}]{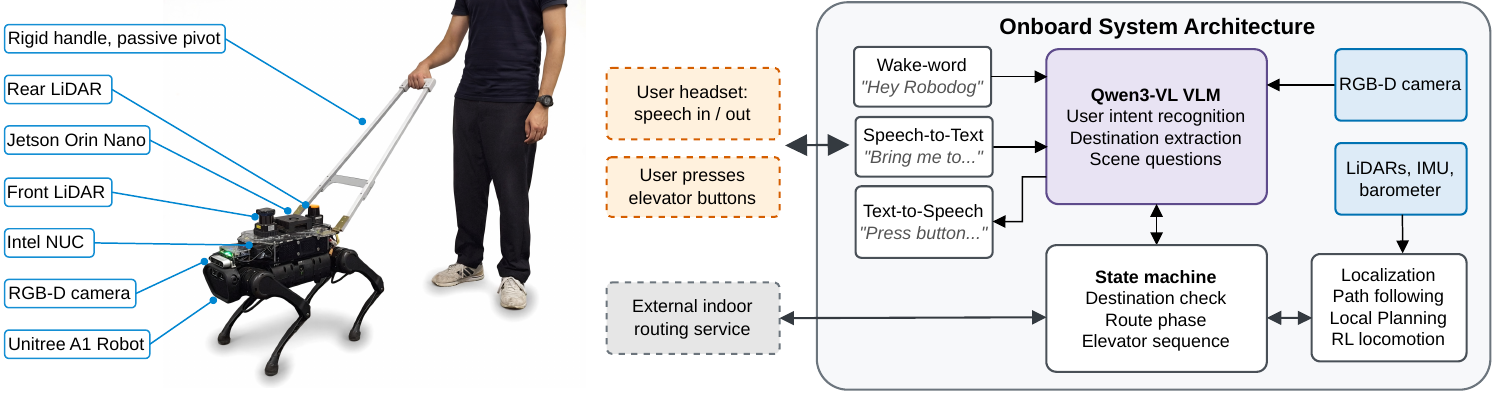}
  \caption{The quadrupedal guide robot. Left: the platform with its sensor backpack and the rigid handle through which the user is guided. Right: system overview. Speech, language, vision, and navigation processing run onboard under a common state machine; the external routing service (dashed grey) is queried once before departure. Dashed orange boxes show the two points at which the user acts: speaking and listening through the headset, and operating the elevator controls while the robot waits.}
  \Description{Left: photograph of a small quadruped robot with a sensor backpack used in this work. A person, visible from the chest down, stands behind the robot holding a white rigid handle attached to the robot. Labels identify the handle with its passive pivot, the front and rear LiDARs, the RGB-D camera, the two onboard computers, and the robot platform. Right: block diagram titled Onboard System Architecture. Wake-word detection, speech recognition, and speech synthesis connect to a multimodal language model that handles intent recognition, destination extraction, and scene questions and also receives the camera image. The model connects to a state machine for destination checking, route phase, and the elevator sequence, which exchanges information with the navigation blocks for localization, path following, local planning, and learned locomotion, fed by the LiDARs, IMU, and barometer. Outside the onboard boundary, dashed boxes show the user's headset, the user pressing the elevator buttons, and the external indoor routing service.}
  \label{fig:teaser}
  \tagstructend
\end{teaserfigure}

\maketitle

\section{Introduction}

Traveling independently through an unfamiliar building requires knowing a route to the destination and moving safely along it. For blind and low-vision (BLV) travelers, unfamiliar indoor spaces remain particularly challenging, because signage and floor plans are visual and accessible route information is often unavailable~\cite{jeamwatthanachai2019indoor,ahmetovic2016navcog}. When a traveler works with a guide dog, the handler and the dog share these responsibilities: the handler maintains orientation and decides where to go, while the dog supports safe mobility and may learn familiar routes over time~\cite{hwang2024companions}. Robotic guides have been proposed to take over a larger share of this work, and surveys and interview studies with prospective users describe what such a robot should do and how it should communicate~\cite{hersh2010survey,kim2025expectations}.

Several guide robots have since been built and evaluated with BLV users. CaBot, a wheeled suitcase-shaped robot, guides along a mapped route to a destination fixed before departure~\cite{cabot}; WanderGuide supports destination-free exploration with spoken descriptions of the surroundings~\cite{kuribayashi2025wanderguide}; and quadrupedal guide robots have been studied for their mobility, guidance behavior, and acceptance~\cite{kim2023transforming,hwang2023configuration,wang2023canquadruped}, most recently GuideNav, which repeats a route demonstrated by a sighted operator~\cite{guidenav}. Two recent evaluations included elevator use. In field trials of a wheeled navigation robot, users chose destinations on a smartphone and were guided into and out of elevator cars, but pressing the buttons occasionally required experimenter assistance~\cite{takagi2025fieldtrials}; Cai et al.~\cite{cai2026navigation} had a quadruped point users to elevator buttons and door handles on a pre-mapped route. Neither study breaks down experimenter assistance by elevator phase. Guiding a user to a destination of their choice in a multi-floor building adds coupled challenges: the robot must resolve a spoken request to a location it can plan to, localize and plan across floors, physically guide the person attached to it, communicate its state non-visually, and coordinate actions it cannot perform itself. Elevators concentrate these challenges. A robot without a manipulator cannot press the call or floor buttons and cannot observe whether the user has done so; it must enter, ride, and exit a confined car together with the user; and it must recognize the destination floor without an interface to the elevator. The problem is therefore not only autonomous navigation but coordinated robot--user mobility with explicit handoffs of responsibility, and such a system has to be evaluated as a coupled pair, including these handoffs.

We present and evaluate a quadrupedal guide robot that combines physical guidance with destination-based wayfinding in a mapped multi-floor building, where destinations are selected at run time; it is not intended or evaluated as a replacement for an animal guide dog. Our robot has neither a manipulator nor an interface to the building, so doors and elevator controls remain the user's responsibility, as they do for service robots that rely on nearby people for such actions~\cite{veloso2015cobots}. Where the robot stops acting and the user must act is therefore part of the interaction design.

The system confirms a spoken destination before motion, executes floor-specific route segments with onboard localization and obstacle sensing, and manages elevator entry, exit, and floor detection while the user presses the buttons at its spoken prompt (Figure~\ref{fig:teaser}). Following task-dependent accounts of autonomy and shared control~\cite{beer2014autonomy,ranganeni2023levels,kamikubo2025omakase}, we report both task outcomes and documented experimenter assistance.

In an evaluation with 20 BLV participants in an occupied university building, all 60 navigation tasks were completed, 44 without documented intervention. Of the 28 interventions, 21 occurred between elevator call and exit: although the robot identified the destination floor correctly in all 20 transitions, experimenters assisted with an installed elevator control in 10 of the 20 multi-floor tasks.

This paper makes three contributions:
\begin{itemize}

    \item An integrated quadrupedal guide robot for multi-floor buildings that takes a user from a confirmed spoken destination to arrival, including elevator transitions with user-operated controls, with speech, language, and vision processing onboard.
    
    \item An evaluation of the proposed system with 20 BLV participants across 60 navigation tasks in an occupied building, reporting task completion, destination-selection and scene-query outcomes, perceived usability, and a characterization of floor identification, destination extraction, and processing latency.
    
    \item An analysis of 28 documented experimenter interventions, independently classified by two researchers, showing that assistance was needed mainly at the elevator-control handoff and during coupled entry and exit, and the design directions that follow for such systems.
\end{itemize}

\section{Related Work}

\subsection{Indoor Robotic Navigation Assistance}

Robotic guidance for blind travelers dates to MELDOG~\cite{tachi1985guidedog}, followed by indoor robotic wayfinding as sensing and mapping became practical~\cite{kulyukin2004wayfinding}.
Surveys of prospective users report that the hard part is how control and information pass between robot and traveler, more than obstacle avoidance
itself~\cite{hersh2010survey}.
Smartphone systems such as NavCog provide turn-by-turn indoor guidance from a building map~\cite{ahmetovic2016navcog} but leave mobility itself to the user.

CaBot~\cite{cabot}, a suitcase-shaped wheeled robot, guides along a mapped route with a vibro-tactile handle and audio feedback and was evaluated with ten blind participants; destinations are fixed in advance and chosen through a physical interface. Later work from the same group added pedestrian warnings~\cite{kayukawa2019bbeep}, removed the prebuilt map~\cite{kuribayashi2023pathfinder}, added spoken scene descriptions for destination-free exploration~\cite{kuribayashi2025wanderguide}, and reported field trials outside the laboratory~\cite{takagi2025fieldtrials}. Nanavati et al.~\cite{nanavati2018coupled} studied the physical coupling between robot and blind traveler.

Quadrupeds offer potential mobility advantages over wheeled platforms, particularly when navigating stairs, curbs, and tight indoor spaces. Early quadruped guide prototypes explored leash-based guidance~\cite{xiao2021leash} and navigation configurations modelled on animal guide-dog work~\cite{hwang2023configuration}. Cai et al.~\cite{cai2024quadruped} used a quadruped to reach environments a wheeled platform cannot, and documented the practical problems that appear outside the laboratory. DeFazio et al.~\cite{defazio2023seeingeye} learn a locomotion controller that responds to the force the handler applies through the handle. Kim et al.~\cite{kim2023transforming} formalize wayfinding, interaction and safety for a quadruped guide. Whether a robot can substitute for an animal guide dog has been tested experimentally~\cite{wang2023canquadruped} and studied ethnographically~\cite{due2023guidedogrobotdog}. The latter found that, unlike the guide dog, the robot could not sense or respond to the handler through the harness.
In a study with 18 BLV participants, Kim et al.~\cite{kim2025expectations} report preferences for a rigid handle and a learning-based controller, together with a need for customization.
GuideNav~\cite{guidenav} uses a vision-only teach-and-repeat approach: a sighted operator demonstrates a route, which the robot later follows using a topological map. We use a prebuilt map and LiDAR to guide first-time visitors to destinations they choose at run time.

\subsection{Speech and Language Interfaces in Assistive Robots}

Language interfaces for assistive navigation have been used both to specify goals and to describe surroundings. DRAGON~\cite{liu2024dragon} guides a blind user to objects and landmarks through free-form dialogue about the visual scene, and WanderGuide~\cite{kuribayashi2025wanderguide} pairs map-less indoor guidance with spoken descriptions of what is nearby. How much the interface should decide for the user remains open: Zhang et al.~\cite{zhang2023followerboss} varied the autonomy level and physical form of a guiding robot and found no single setting that all participants preferred, and studies of shared control with blind travelers report similar findings~\cite{ranganeni2023levels,kamikubo2025omakase}. 
Recent work further shows that blind users refine when they delegate navigation and social interaction to a robot with repeated use~\cite{hata2026delegation}.
WanderGuide generates its scene descriptions with cloud inference~\cite{kuribayashi2025wanderguide}; ours runs speech, language, and vision processing onboard, independent of connectivity during guidance.

\subsection{Elevators and Handoffs to the User}

Mobile robots in multi-floor buildings have handled elevators in two ways. Some operate the controls themselves with a manipulator and button recognition~\cite{klingbeil2010elevators}. Others follow the symbiotic-autonomy approach of the CoBots, which asked nearby building occupants to press the buttons and to accompany the robot into and out of the car~\cite{rosenthal2010symbiotic,veloso2015cobots}. In both cases the person acting, if any, is a sighted bystander rather than the robot's user. A guide robot without a manipulator presents a third situation: the person operating the control is the blind traveler, who must locate it non-visually, and the robot cannot observe whether the action succeeded.
Takagi et al.~\cite{takagi2025fieldtrials} encountered this situation in field trials: their robot guided users into and out of elevator cars, but locating the buttons was challenging and occasionally required experimenter assistance.
Cai et al.~\cite{cai2026navigation} designed for it: their quadruped stops where the user can reach a detected button or handle, points its head at it, and adapts its motion during manipulation.
Our robot gives only a spoken prompt from a mapped pose; we examine the journey around the handoff, from a destination spoken at run time through floor identification without an elevator interface to the coupled exit, and report the assistance required in each phase.

\subsection{Reporting Failures and Interventions}

Interventions per unit of time were proposed early as a common HRI metric for navigation~\cite{steinfeld2006metrics}, and robot failures have since been classified by source and by their effect on the interaction, distinguishing technical failures from breakdowns of the human--robot interaction itself~\cite{carlson2005ugv,honig2018failures}.
Guide-robot studies increasingly report experimenter assistance alongside task outcomes: GuideNav reports trajectory-level interventions and separately notes technical malfunctions excluded from those counts~\cite{guidenav}. Field trials document operator assistance~\cite{takagi2025fieldtrials}, and shared-control and mobility studies examine how assistance and recovery are negotiated~\cite{ranganeni2023levels,kamikubo2025omakase,williams2013pray}. We follow this practice, include both user assistance and technical recovery, and describe each event by the experimenter's action, the system function involved, and the route phase.

\section{System}
\label{sec:system}

The system integrates spoken destination selection, physical guidance, building-scale navigation, elevator transitions, and on-demand scene description into a single guide-robot interaction. Figure~\ref{fig:teaser} summarizes the deployed architecture and the information flow between its main components.

\subsection{Design Requirements}

The design was guided by five requirements motivated by prior work~\cite{hwang2024companions,kim2023transforming,cabot} and by deployment in an occupied building. \textbf{(R1) Continuous physical guidance:} motion onset, stops, and direction changes should be conveyed through the physical connection rather than only through speech. \textbf{(R2) Flexible destination selection:} users should be able to request rooms or facilities in natural speech, while the interpreted destination must be explicit before motion begins. \textbf{(R3) User-aware multi-floor navigation:} navigation should account for the coupled robot--user pair and support destinations across floors without routes being demonstrated beforehand. \textbf{(R4) Accessible state information:} system state and required user actions should be communicated non-visually, with additional information about the surroundings available on request. \textbf{(R5) Responsive onboard interaction:} speech, language, and visual interaction should operate onboard without continuous connectivity during guidance.

\subsection{Platform and Physical Guidance}
\label{sec:platform}

\paragraph{Platform and guidance interface.}
We extend our earlier navigation work~\cite{plozza2024nav,plozza2025track} using a Unitree A1 with a custom backpack for sensing, computing, and power. Guide-specific sensing comprises front- and rear-facing planar LiDARs, a forward-facing RGB-D camera, and a barometer for elevator transitions. The participant walks behind the robot holding a rigid guidance handle attached to the backpack. A passive rotational degree of freedom lets the handle swivel vertically to accommodate different user heights while transmitting motion onset, stops, and direction changes mechanically to the user's hand (R1). The quadruped was chosen for its prospective ability to handle steps; stair guidance was out of scope and all floor changes used an elevator.

\paragraph{Planning for the coupled pair.}
Throughout this study, the planner used a fixed, enlarged footprint covering both robot and user. Our earlier system adapted the footprint to the user's estimated position~\cite{plozza2025track}.

\paragraph{Guidance-centred locomotion.}
Physical guidance couples the user's motion to the robot's, making locomotion part of the interaction~\cite{defazio2023seeingeye}.
A proprioceptive policy trained with reinforcement learning on IMU and joint-encoder input tracks the commanded velocity at a fixed point shifted toward the guidance handle rather than at the base center, so that during turns the base translates while rotating and the motion is realized closer to the handle.
Our earlier system transformed this velocity command for the stock A1 controller~\cite{plozza2025track}; here, the learned policy tracks it directly.
A learned state estimator provides odometry. The same policy, estimator, and guidance point were used throughout the study.

\subsection{Spoken Interaction}
\label{sec:speech}

The spoken interface supports destination selection, navigation-state feedback, and on-request scene queries in German or English. The user speaks and listens through a headset with a single on-ear earphone. Every interaction begins with the wake phrase ``Hey Robodog.'' After a one-time language selection, the system asks whether to start navigation or enter camera mode.

\paragraph{Destination selection.}
The user's utterance is transcribed and passed to a language model for structured destination extraction. The system already knows the current building, so users can request a room by floor and room number or a functional destination, such as the nearest restroom. The model returns a candidate destination or an invalid state. Candidates are checked against the building database, and the robot repeats the resolved destination and asks for confirmation, re-prompting if it is invalid or not confirmed. Navigation starts only after a valid destination has been confirmed (R2).

\paragraph{Navigation feedback and action handoffs.}

During guidance, the robot announces turns, reversing, the approach to the elevator, and arrival at the destination, supplementing the directional information conveyed through the handle. At the elevator, it indicates when to press the external call button and which in-car floor button to select, including its relative position among the controls. The panel in the study building had raised floor labels but no Braille. The handoff is implemented as a dedicated system state: the robot announces the required action and waits. Having no interface to the elevator and no way to sense the panel, it infers progress only from door opening and barometric evidence of car motion. The deployed system therefore gave no confirmation that the action had been completed, no timeout, and no recovery prompt when a control was not found. Section~\ref{sec:interventions} reports the interventions that resulted.

\paragraph{On-request scene description.}
In camera mode, the robot captures an image of the current scene and combines it with the user's spoken question as input to the multimodal model. Responses are limited to one sentence, use the selected language, and are informational only: they cannot alter navigation or command motion.

\subsection{Navigation and Floor Changes}
\label{sec:nav}

\paragraph{Route generation and execution.}
After the user confirms the destination, the robot queries ETH Zurich's PolyMaps~\cite{routingservice} for a stair-free route divided into floor-specific segments. PolyMaps is a public campus service not built for the robot; it supplies destinations, routes, elevator positions, and floor heights. Robot-specific preparation comprised a planar LiDAR map per floor and the elevator-control positions. On each floor, the robot localizes against a prerecorded static map, while live LiDAR measurements update the local obstacle representation and allow replanning around obstacles encountered during navigation. The service is used only before departure; if the query fails, the robot reports this and asks for the destination again. Localization, local planning, locomotion, and interaction run onboard (R5).

\paragraph{Elevator transitions.}

Multi-floor routes invoke a dedicated elevator sequence. The robot navigates to the elevator, waits for the user-operated controls described above, and uses LiDAR-based door detection for entry and exit. It exits backwards rather than turning inside the car (Figure~\ref{fig:study-overview}), avoiding the additional space required to turn the physically coupled robot--user pair. During entry and exit, the local planner with the fixed pair footprint and slower settings remains the only obstacle avoidance mechanism. If the doors close before entry, the robot returns to the call button and asks the user to call again. The backward exit relies on the car's door-obstruction sensors while the pair is in the doorway.

\paragraph{Floor identification.}
The system has no interface to the elevator controller, audible floor announcements are not always present, and the car may stop at intermediate floors when called by other users, so a door opening alone does not indicate arrival. Barometric and inertial measurements are therefore combined to estimate vertical travel and detect the requested floor, after which navigation continues on the corresponding floor map.

\subsection{Implementation}
\label{sec:impl}
The deployed system uses an Intel NUC10i7FNKN for mission control, ROS navigation, audio processing, and automatic speech recognition (ASR), and an NVIDIA Jetson Orin Nano with 8\,GB memory for language and vision inference. Navigation uses the ROS Navigation Stack~\cite{marder2010office}, with AMCL~\cite{fox1999mcl} for localization and TEB~\cite{teb_planner} for local planning. Sensing comprises Hokuyo UTM-30LX-EW and UST-10LX LiDARs, an Intel RealSense D435, a barometric sensor, and the A1's onboard IMU and joint encoders. Wake-word detection, transcription, and speech synthesis use Picovoice Porcupine~\cite{porcupine}, Parakeet-TDT-0.6B-v3~\cite{sekoyan2025parakeet}, and Piper~\cite{piper}, respectively. Destination extraction and scene queries share one multimodal model, Qwen3-VL~4B Instruct (Q4\_K\_M)~\cite{bai2025qwen3vltechnicalreport}, executed through \texttt{llama.cpp}~\cite{llamacpp} on the Orin Nano. Sharing one model avoids running separate language and vision models within the 8\,GB memory budget. Code and the locomotion training configuration are available at \url{https://github.com/ETH-PBL/quadruped-guide-robot}.

\section{Study Design}

\subsection{Participants}

Twenty BLV adults (10 female, 10 male), aged 26--87 (mean 54.7, SD 15.7), were recruited through a national association for blind and visually impaired people. Table~\ref{tab:participants} summarizes the sample. Participants used varied everyday mobility aids (Supplementary Material~2); no prior experience with robots was required.

\begin{table}[t]
  \caption{Aggregate participant characteristics ($N=20$). Remaining-vision categories are mutually exclusive.}
  \Description{Participant characteristics for twenty BLV adults. The sample comprised ten female and ten male participants. Mean age was 54.7 years, with a standard deviation of 15.7 and a range from 26 to 87. Eight participants were totally blind, three had brightness perception without form vision, four had under ten percent remaining vision, and five had ten to twenty percent remaining vision in at least one eye.}
  \label{tab:participants}
  \centering
  \small
  \begin{tabular}{@{}lr@{}}
    \toprule
    Characteristic & Summary \\
    \midrule
    Age, mean (SD), range & 54.7 (15.7), 26--87 \\
    Female / male & 10 / 10 \\
    Totally blind & 8 \\
    Brightness perception only & 3 \\
    $<10\%$ remaining vision & 4 \\
    10--20\% in at least one eye & 5 \\
    \bottomrule
  \end{tabular}
\end{table}

\begin{figure*}[ht]
  \centering
  \includegraphics[width=0.91\textwidth,alt={Five photographs show elevator use, corridor guidance, office arrival, and a restroom warning sign. Floor plans trace the three task routes and mark the photograph locations.}]{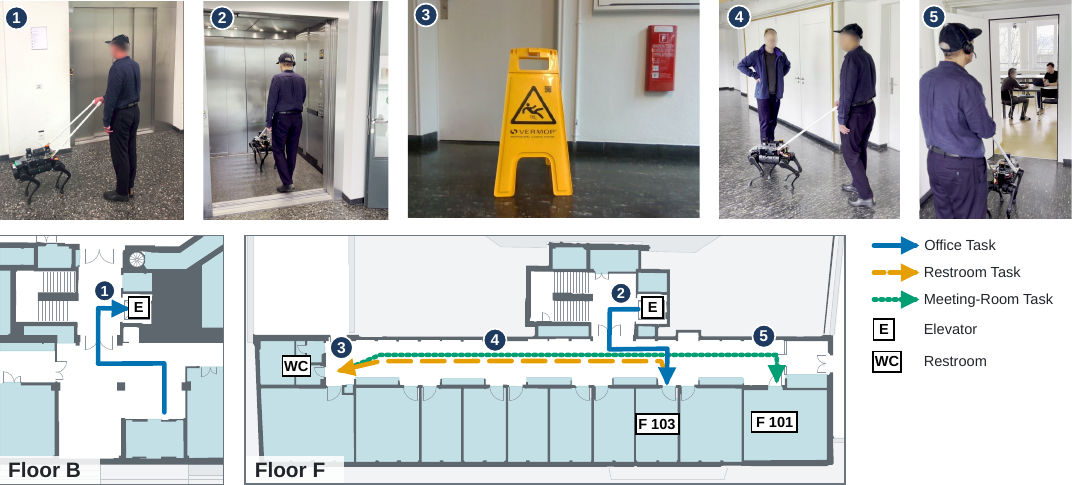}
  
    \caption{Study environment and tasks. Bottom: routes of the three tasks on floors~B and~F, performed in a fixed order: office task from the entrance via the elevator (E) to \texttt{F\,103}, restroom task to the nearest restroom (WC), and meeting-room task to \texttt{F\,101}. Numbers mark where the photographs were taken. Top: (1)~at the call button after calling the elevator; (2)~backward exit from the car, in-car controls on the right; (3)~the robot's camera image at the restroom door with the maintenance warning sign, as used in camera mode; (4)~the robot passing a person in the corridor; (5)~arrival at the occupied office. Photographs 1--2 and 4--5 are from a demonstration run with a blind demonstrator who did not take part in the study; (3) was captured during a study session.}
    \Description{Top row, five photographs. One: a visually-impaired user holding the robot's rigid handle stands facing an elevator, the call panel in front of him. Two: the man and the robot leave the elevator car backwards, the in-car button panel on the right. Three: a yellow warning sign on the floor in front of a restroom door, seen from the robot's camera. Four: the robot leads the man along a corridor past a standing person. Five: the man stands at the open door of an office with people at desks inside. Bottom: floor plans of floor B and floor F with the three task routes drawn as a solid, a dashed, and a dotted line, the elevator marked E, the restroom marked WC, offices F 103 and F 101 labelled, and numbered markers at the photograph locations.}
  \label{fig:study-overview}
\end{figure*}

\subsection{Environment and Tasks}
\label{sec:env}

The study took place in an occupied, multi-floor university building for which the system was preconfigured. Each participant performed three tasks in a fixed order, starting at the main entrance on floor~B; Figure~\ref{fig:study-overview} shows the routes on both floors:

\begin{enumerate}

  \item \emph{Office task.} Navigate to office \texttt{F 103}, which requires an elevator transition from floor~B to floor~F, then ask two questions about the room in camera mode.
  
  \item \emph{Restroom task.} Navigate to the nearest restroom on floor~F, stated by function rather than by room code, then use camera mode to check whether it was usable. A yellow maintenance warning sign was deliberately placed in front of the door.
  
  \item \emph{Meeting-room task.} Navigate to meeting room \texttt{F\,101} on the same floor, then ask two more questions in camera mode.
  
\end{enumerate}

The design yielded 20 sessions and 60 navigation tasks, with one elevator transition in the office task of each session. The elevator remained in normal service: cars carrying other passengers did arrive, although none rode with a participant apart from the safety operator.
During the restroom and the meeting-room tasks, a single person deliberately moved slowly in the robot's path, requiring it to navigate around them.

\subsection{Procedure}

The ETH Zurich Ethics Commission reviewed the protocol, consent materials, and consent procedure. The Vice President for Research approved the project (26~ETHICS-008). Sessions lasted approximately 45 minutes. After a spoken introduction, participants explored the robot and guidance handle by touch and adjusted the handle before the first task. The participant information and consent materials were read aloud in full, after which participants gave verbal informed consent. They could stop or withdraw at any time without giving a reason. All participants chose German, which was used for both robot interaction and questionnaire administration.

The safety procedure was communicated verbally: an experimenter remained within arm's reach and could stop the robot immediately, and participants were instructed to speak up or release the handle if they felt unsafe, which signalled the safety operator, who held an enable switch throughout, to stop the robot. Two experimenters attended each session in fixed roles. One accompanied the participant and provided any assistance required. The other kept a contemporaneous written log, recording every occasion on which the team acted outside the planned protocol. Both could stop the robot. Assistance was sometimes provided proactively to limit frustration.

The three expectation items were administered verbally before the tasks. After completing the tasks, participants answered the remaining questionnaire items verbally and provided open-ended comments. Supplementary Material~1 provides the German and English questionnaire.

\subsection{Measures and Intervention Coding}
\label{sec:measures}

We report task completion, destination-selection attempts, camera-query outcomes, and experimenter interventions. A navigation task is one prescribed journey, and further spoken attempts to resolve its destination are dialogue retries, not new tasks. A task was completed without intervention only if its prescribed goal was reached without unplanned experimenter assistance.  Participant operation of the external and in-car elevator controls, dialogue retries, and destinations the participant confirmed were part of the nominal interaction and were not themselves interventions.

Perceived usability was measured with the ten-item System Usability Scale (SUS)~\cite{brooke1996sus}. Four additional items assessed awareness of the surroundings, communication clarity, system-state transparency, and physical-guidance comfort. Three matched items assessed confidence, safety, and trust before and after the tasks. These items are reported on a normalized 0--4 scale, with higher values more favorable. Given the verbal administration by the experimenter, questionnaire results are reported descriptively.

Intervention events were identified retrospectively from the observer's contemporaneous session log, consulting the recorded robot state (sensor streams, navigation and elevator state, speech transcripts, model inputs and outputs) for context. An intervention was an experimenter action or instruction beyond prescribed safety shadowing and nominal study interaction that assisted task continuation. A continuous episode addressing one problem counted as one event. A later episode counted separately once nominal operation had resumed. Assistance at the external call button and at the in-car floor controls was counted separately when it occurred on both occasions. Problems without a documented experimenter action were excluded.

Two researchers independently classified the same 28 documented events from their descriptions and accompanying evidence notes, assigning one primary label on each of three dimensions: action (user-facing assistance, technical recovery, or safety override), system boundary (spoken destination interaction, navigation/localization, elevator-control handoff, elevator-transition logic, physical guidance/locomotion, or camera interaction), and route phase. Following reporting guidance for coded data in HCI~\cite{mcdonald2019irr}, we report agreement before reconciliation: 28/28 (100\%) for action, 28/28 (100\%) for boundary, and 27/28 (96.4\%) for phase. The single disagreement was resolved by discussion, and results use the consensus labels.

\section{Results}

\subsection{Deployment and Task Outcomes}
\label{sec:task-outcomes}

All 20 participants reached all prescribed goals (60 completed navigation tasks). Where assistance occurred, it took place within the ongoing task rather than by restarting it. Forty-four tasks (73.3\%) were completed without documented intervention, and the other 16 fell in 14 sessions. Intervention-affected tasks comprised 13/20 multi-floor office tasks, 2/20 restroom tasks, and 1/20 meeting-room tasks. Routes differed and were performed in a fixed order, so these counts describe the deployment rather than support comparisons among tasks.

\paragraph{Interaction outcomes.}
The 60 tasks produced 96 logged destination requests. In 41 tasks the first spoken request was confirmed as the prescribed destination and started navigation. The other 19 tasks needed one or more further requests, and the three spoken-destination interventions in Table~\ref{tab:interventions} all fall within these 19. In four of these tasks the participant confirmed a destination other than the prescribed one, navigation started toward it as designed, and the participant then issued a new request. Participants entered camera mode 60 times and asked 108 questions, excluding 10 spoken stop commands and five empty recordings. Every question received a one-sentence spoken answer, four of which declined the question or asked for rephrasing. All 20 participants used camera mode at the restroom door. In 19 sessions at least one answer referred to a wet or slippery floor, and eight of these named the warning sign itself. In the remaining session the ASR rendered \emph{WC} as \emph{W\"asche} (laundry) and the answer was unusable (P07).
One participant asked whether the restroom could be used and, from the camera image in Figure~\ref{fig:study-overview}(3), was told (translated) \emph{``No, the restroom is not usable because there is a wet area that should be avoided''} (P19).
We did not assess the semantic accuracy of the answers.

\subsection{Experimenter Interventions}
\label{sec:interventions}

The 28 documented events comprised 15 user-facing assistance episodes, 12 technical recoveries, and one safety override. Twenty-five occurred during the multi-floor task, two during the restroom task, and one during the meeting-room task. Twenty-one events (75.0\%) occurred from elevator call through exit. The safety override occurred when an elevator car arrived crowded with other passengers while the robot was waiting to enter with the participant. The experimenter stopped the robot manually and returned it to the waiting state, and the task was completed afterwards. Table~\ref{tab:interventions} breaks the events down by system boundary and route phase.

\begin{table*}[t]
  \centering
  \caption{Documented interventions by system boundary and route phase, with one representative episode per category. Each event has one primary boundary label. Affected tasks are unique participant--task units, with denominators of 20 multi-floor tasks for elevator-specific boundaries and 60 navigation tasks otherwise. Task counts overlap across rows.}
  \Description{Twenty-eight interventions: 13 elevator-control handoffs, five navigation or localization events, four elevator-transition logic events, three spoken destination interaction events, and three physical guidance or locomotion events. Twenty-one occurred from elevator call through exit. The last column gives one example episode for each category.}
  \label{tab:interventions}
  \small
  \setlength{\tabcolsep}{4pt}
  \begin{tabular}{@{}p{0.19\textwidth}rp{0.085\textwidth}p{0.26\textwidth}p{0.34\textwidth}@{}}
    \toprule
    System boundary & Events & Affected tasks & Route phase(s) & Representative episode \\
    \midrule
    Elevator-control handoff & 13 & 10/20 & Call/wait (8); floor selection/travel (5) & The participant could not locate the external call button from the spoken instruction; the experimenter helped them find it (P17) \\
    Navigation/localization & 5 & 5/60 & Navigation (3); elevator entry (1); goal approach (1) & Localization failed during corridor navigation; the experimenter relocalized the robot manually and navigation resumed (P10) \\
    Elevator-transition logic & 4 & 3/20 & Call/wait (3); elevator entry (1) & After another person left the car and the doors closed, the robot looped in its entry logic; the experimenter moved it back to the waiting state (P06) \\
    Spoken destination interaction & 3 & 3/60 & Goal selection (3) & After three unsuccessful spoken attempts to request the restroom, the experimenter set the destination manually (P09) \\
    Physical guidance/locomotion & 3 & 3/60 & Elevator entry (1); elevator exit (2) & Resistance from the participant during the backward exit triggered the controller’s joint-angle stop; the experimenter restarted the system (P13) \\
    \midrule
    Total & 28 & 16/60 & 21/28 from elevator call through exit & 15 assistance; 12 technical recovery; 1 safety override \\
    \bottomrule
  \end{tabular}
\end{table*}

\subsection{Perceived Usability and Experience}
\label{sec:subjective-results}

\begin{figure}[t]
  \centering
  \includegraphics[width=0.98\columnwidth,alt={Mean ratings before and after the tasks rose from 3.25 to 3.60 for confidence, 3.20 to 3.60 for safety, and 3.35 to 3.65 for trust.}]{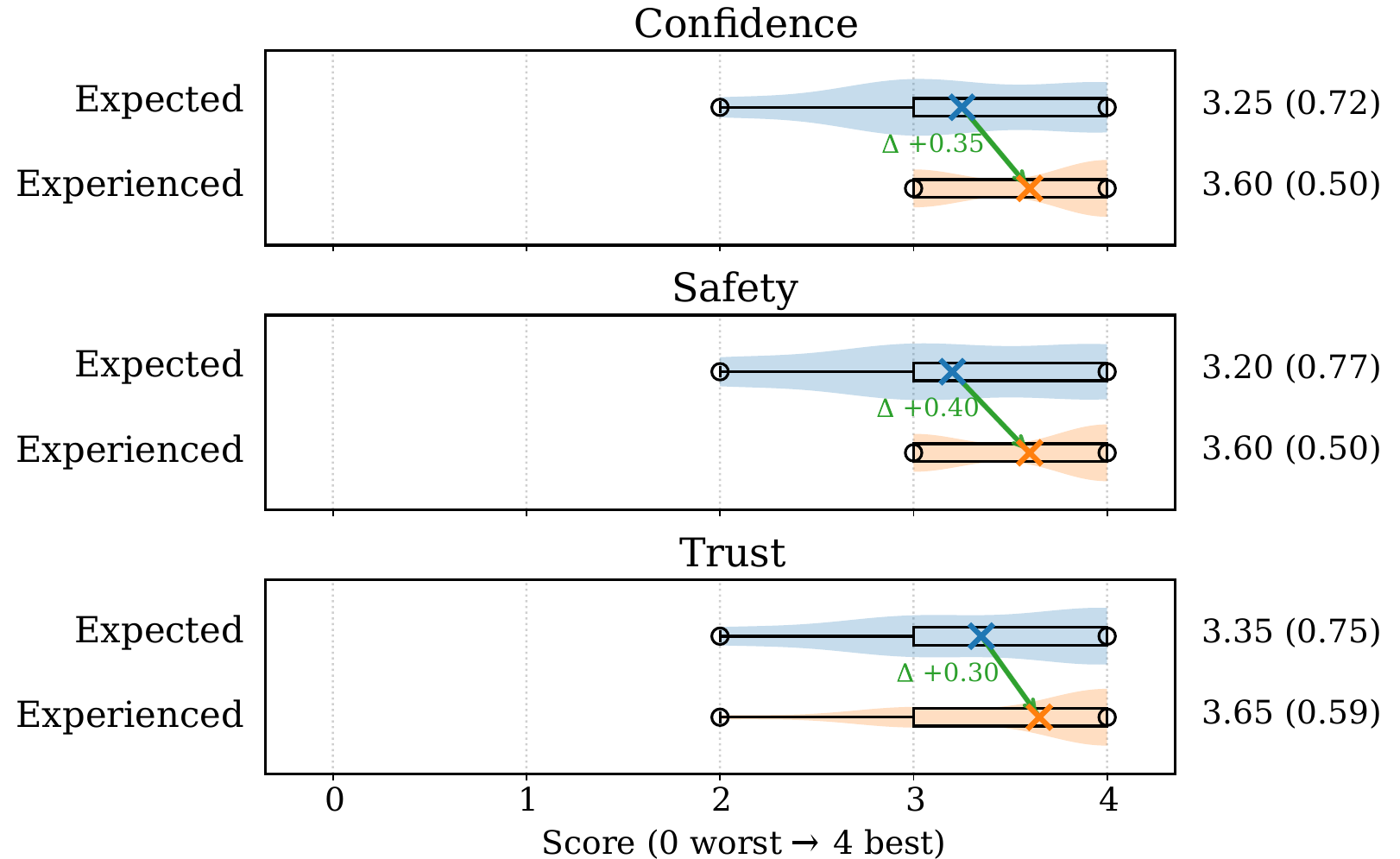}
  \caption{Confidence, safety, and trust before and after the tasks, on the normalized 0--4 scale ($N=20$). Results are descriptive.}
  \Description{Three panels show the distribution of pre-task and post-task ratings for confidence, safety, and trust. Mean confidence changes from 3.25 to 3.60, safety from 3.20 to 3.60, and trust from 3.35 to 3.65.}
  \label{fig:usability}
\end{figure}

The mean SUS score was 85.5 (SD 8.3; median 85.0, interquartile range 81.9--92.5; range 70--100). Among the four additional items, communication clarity was rated highest (mean 3.45, SD 0.60), followed by comfort of physical guidance (3.25, SD 0.72), transparency of system state (3.15, SD 0.81), and awareness of the surroundings (2.85, SD 1.04). Mean confidence increased from 3.25 (SD 0.72) before the tasks to 3.60 (SD 0.50) afterwards. Eight participants increased, ten were unchanged, and two decreased (Figure~\ref{fig:usability}). Safety increased from 3.20 (SD 0.77) to 3.60 (SD 0.50), with the same 8/10/2 distribution. Trust increased from 3.35 (SD 0.75) to 3.65 (SD 0.59). Five participants increased and 15 were unchanged. Expectations were already high, and these descriptive within-session changes should not be interpreted as causal effects.

Open-ended comments were noted in shorthand by the experimenter in German and are paraphrased here. About half of the participants commented positively on the experience: they described the interaction as natural and the speech as clear (P08), found the physical guidance pleasant (P09, P10), said they could stop attending to what might be in their way (P14, P20), and named places where they would want such a robot, such as train stations, airports, supermarkets, and outdoors (P12, P15, P20). The remaining comments were suggestions. Four participants wanted less spoken feedback or fewer confirmation questions once they knew the system (P13, P16, P17, P19), two wanted a faster walking speed (P07, P13), and several described the motion as slightly wavy or noted a jolt at the start of the backward exit (P05, P07, P09). Two comments concerned the elevator stopping position: one participant was left too far from the panel to reach it (P04), and another asked the robot to stop closer to the buttons (P03).

\subsection{Supporting System Characterization}
\label{sec:system-characterization-results}

\paragraph{Elevator transitions.}
Barometric floor identification selected the correct destination floor in all 20 elevator transitions, and navigation resumed on the correct floor map each time. The four elevator-transition-logic events in Table~\ref{tab:interventions} occurred during call/wait and entry, before the car moved, and none concerned floor identification.

\paragraph{Destination extraction on deployment utterances.}
\label{sec:model-selection}

\begin{table*}[t]
  \centering
  \caption{Destination-extraction accuracy on 96 logged requests, ranked by overall accuracy. The deployed model is bold. All listed models used the same prompt, 4k context, and 20-token output cap. The ten evaluated models omitted here (0.6--6.9\,B parameters) scored 12.5--70.8\%.}
  \Description{Table of destination-extraction accuracy for seven language models. The deployed Qwen3-VL 4B at Q4 quantization reaches 84.4 percent overall, 89.8 percent on room destinations, 68.8 percent on restroom requests, and 100 percent on invalid requests, matching the 8B model of the same family. Other models trade room-destination accuracy against restroom accuracy. Qwen2.5-VL 3B reaches 69.4 percent on rooms but 12.5 percent on restroom requests.}
  \label{tab:models}
  \small
  \setlength{\tabcolsep}{3.5pt}
  \begin{tabular}{@{}l c r c r r r r r@{}}
    \toprule
    Model & Multimodal & Params & Quant. & Size & Overall (\%) & Room ($n{=}49$) & Restroom ($n{=}32$) & Invalid ($n{=}12$) \\
    \midrule
    Qwen3-VL 8B & Yes & 8.2\,B & Q4\_K\_M & 5.0\,GB & 84.4 & 91.8 & 65.6 & 100.0 \\
    \textbf{Qwen3-VL 4B (deployed)} & Yes & 4.0\,B & Q4\_K\_M & 2.5\,GB & \textbf{84.4} & \textbf{89.8} & \textbf{68.8} & \textbf{100.0} \\
    Qwen3-VL 4B & Yes & 4.0\,B & Q8\_0 & 4.3\,GB & 80.2 & 85.7 & 65.6 & 91.7 \\
    Nemotron-3 Nano 4B & No & 4.0\,B & Q4\_K\_M & 2.8\,GB & 79.2 & 67.3 & 90.6 & 91.7 \\
    Qwen3-VL 2B & Yes & 1.7\,B & Q8\_0 & 1.8\,GB & 78.1 & 79.6 & 68.8 & 91.7 \\
    SmolLM3 3B & No & 3.1\,B & Q4\_K\_M & 1.9\,GB & 77.1 & 79.6 & 62.5 & 100.0 \\
    Qwen2.5-VL 3B & Yes & 3.1\,B & Q4\_K\_M & 1.9\,GB & 52.1 & 69.4 & 12.5 & 75.0 \\
    \bottomrule
  \end{tabular}
\end{table*}

The deployed Qwen3-VL~4B model was chosen before the study for its memory footprint. The evaluation reported here is retrospective and did not inform that choice. We evaluated it on the 96 destination requests logged across the 20 sessions: 49 room destinations, 32 restroom requests, 12 requests that should be rejected because they named no valid room, and three aborts. Requests were supplied as the ASR transcripts the robot actually received, and model outputs were resolved against the building database before scoring, as in the deployed pipeline. Reference labels were assigned manually.
Because the study prescribed three destinations, the requests are near-duplicates, and the results characterize the observed requests rather than general destination understanding. For context, the table lists seven of the 17 quantized open-weight models we evaluated (0.6--8.2\,B parameters)~\cite{bai2025qwen3vltechnicalreport,bai2025qwen25vl,nvidia2025nemotron,bakouch2025smollm3}.

The deployed model matched the 8B model of the same family (84.4\% overall) at half the on-disk size and rejected all 12 invalid requests. The restroom errors (68.8\% accuracy) have a single source: all 21 correctly transcribed restroom requests were resolved correctly, whereas only one of the 11 in which ASR corrupted the German \emph{WC} into a near-homophone (\emph{Witze}, \emph{Wetze}, \emph{Witzi}) was recovered. Robustness to ASR corruption of one high-frequency word, rather than model size, was the limiting factor in this pipeline.

\paragraph{Processing latency.}
Speech recognition of a three-second utterance took 315\,ms on the NUC (real-time factor 0.105). Destination extraction on the Orin Nano averaged 921\,ms over the logged destination utterances. Together these imply approximately 1.24\,s of post-utterance processing for a three-second request, excluding speech synthesis and audio playback.

\section{Discussion and Design Implications}

The deployment shows the integrated system operating end to end with BLV users in an occupied building, with every destination reached and high perceived usability. The 28 documented interventions identify remaining barriers to independent use that completion counts or subjective ratings alone would not reveal. Because assistance was sometimes given proactively, the counts describe the support provided under the study protocol rather than establish which tasks participants could not have completed on their own.

Elevator use accounted for 21 of the 28 documented interventions, including assistance with the installed controls in 10 of the 20 multi-floor tasks. One followed incorrect spatial guidance about the call button, and the others involved locating or operating an installed control. Assigning these actions to the user therefore leaves an accessibility requirement within the interaction, and the deployed handoff---announce the action, then wait, without confirmation, timeout, or recovery prompt---was where assistance was most often needed during guided travel. More precise non-visual guidance to the control, confirmation that the action was completed, and a recovery prompt when nothing happens are design directions suggested by these observations, not improvements evaluated here.

Cai et al.~\cite{cai2026navigation} evaluated the first of these directions. In both systems the user presses the elevator button, but their quadruped stops where the user can reach the button and points to it, whereas ours stops at a mapped pose, gives a spoken instruction, and waits. Our handoff is therefore closer to their non-adaptive baseline, with which their participants took longer to locate the button; the reach problems reported by P03 and P04 are consistent with that result. Their controlled tasks isolate the interaction at the control, while our deployment covers the whole elevator trip, in which eight of the 21 elevator-phase interventions involved transition logic (4), coupled entry or exit (3), or navigation (1) rather than the controls.

Entry and exit also exposed issues in coupled motion. Experimenters gave positioning instructions at the elevator frame, and resistance during the backward exit triggered an automatic stop followed by an experimenter restart. Clearance for the robot alone does not ensure that the user can follow through a constrained space or during backward motion. Transition maneuvers should account for the user's position and communicate how to follow the robot through them.

Destination validation and user confirmation constrained the transition from language-model output to motion. Together with the elevator observations, this illustrates why evaluations of assistive robots should report what users and robots are each expected to do, where experimenter assistance occurs, and how that assistance affects task outcomes, alongside subjective measures.

\section{Limitations}
\label{limitations}

This descriptive study involved one building, three fixed-order routes, and one session per participant, without a comparison condition. It cannot establish comparative performance, long-term adoption, or generalization to other buildings. Participants did not share the elevator car with other building users, although occupied cars did arrive. Stair guidance, the information transmitted through the handle (R1), and the semantic accuracy of scene descriptions were not evaluated separately. All participants chose German, so the English interaction path was not exercised in the study. The system used prebuilt maps, an external service for initial routing, and a fixed coupled-pair footprint. Questionnaires were administered verbally by the experimenter present in the sessions and may be affected by social-desirability bias. Intervention counts depend on the completeness of the session log and on when experimenters chose to assist. Events that left no trace cannot be recovered, so the counts are a lower bound. Independent classification by two authors addresses label consistency, not the completeness of event identification.

\section{Conclusion}

We presented a quadrupedal guide robot that integrates spoken destination selection, physical guidance, multi-floor navigation with user-operated elevator controls, and onboard scene description, and deployed it with 20 BLV participants in an occupied building. All prescribed destinations were reached, 44 of 60 tasks without documented intervention. Of the 28 documented interventions, 21 occurred between elevator call and exit, most of them at the handoff to the user rather than in the robot's navigation or floor identification. The results motivate non-visual support for locating and operating controls, confirmation of user actions, and entry and exit maneuvers designed for the coupled robot--user pair. Repeated-use studies across buildings are needed to evaluate whether such changes reduce experimenter assistance.

\begin{acks}
We thank our study participants for their feedback and the PolyMaps team for their support.
This work was supported by the ETH Future Computing
Laboratory (EFCL).
\end{acks}

\bibliographystyle{ACM-Reference-Format}
\bibliography{sample-base}

\appendix
\onecolumn

\section{Supplementary Material 1: Study Questionnaire}

This material accompanies the paper
\emph{A Quadrupedal Guide Robot for Multi-Floor Indoor Navigation
with Blind and Low-Vision Users}.

The questionnaire was administered verbally.
Items 0.1--0.3 were administered before the navigation tasks;
items 1--17 were administered after all tasks.
All 20 participants used German. The ten German SUS statements match those reproduced by
\href{https://ux247.com/de/ux-surveys/}{UX24/7}.
The English wording is provided for reference.
Original item numbers are retained.

\subsection{Response Scale}

All items except the open-feedback prompt (item~17) used the
following five-point response scale.

\begin{center}
\begin{tabularx}{\textwidth}{@{}lYY@{}}
\toprule
\textbf{Value} & \textbf{German} & \textbf{English} \\
\midrule
1 & Stimme überhaupt nicht zu & Strongly disagree \\
2 & Stimme eher nicht zu & Rather disagree \\
3 & Weder noch & Neither agree nor disagree \\
4 & Stimme eher zu & Rather agree \\
5 & Stimme voll zu & Strongly agree \\
\bottomrule
\end{tabularx}
\end{center}

\subsection{Pre-Task Expectations}

\begin{center}
\begin{tabularx}{\textwidth}{@{}p{0.07\textwidth}YY@{}}
\toprule
\textbf{ID} & \textbf{German} & \textbf{English} \\
\midrule

0.1 &
Ich erwarte, dass ich mich im Umgang mit dem System sehr sicher fühle. &
I expect to be very confident with the system. \\[5pt]

0.2 &
Ich erwarte, dass ich mich mit dem System sehr sicher fühle. &
I expect to feel very safe with the system. \\[5pt]

0.3 &
Ich erwarte dem System zu vertrauen. &
I expect to trust the system. \\

\bottomrule
\end{tabularx}
\end{center}

\subsection{Post-Task System Usability Scale (SUS)}

\begin{center}
\begin{tabularx}{\textwidth}{@{}p{0.07\textwidth}YY@{}}
\toprule
\textbf{ID} & \textbf{German} & \textbf{English} \\
\midrule

1 &
Ich denke, dass ich dieses System häufig nutzen möchte. &
I think I would like to use this system frequently. \\[5pt]

2 &
Ich fand das System unnötig kompliziert. &
I found the system unnecessarily complex. \\[5pt]

3 &
Ich fand das System einfach zu bedienen. &
I thought the system was easy to use. \\[5pt]

4 &
Ich glaube, ich bräuchte die Unterstützung einer technischen Person,
um dieses System nutzen zu können. &
I think that I would need the support of a technical person to be
able to use this system. \\[5pt]

5 &
Ich fand, dass die verschiedenen Funktionen in diesem System
gut integriert waren. &
I found the various functions in this system were well integrated. \\[5pt]

6 &
Ich fand, dass dieses System zu inkonsequent war. &
I thought there was too much inconsistency in this system. \\[5pt]

7 &
Ich könnte mir vorstellen, dass die meisten Menschen sehr schnell
lernen würden, mit diesem System umzugehen. &
I would imagine that most people would learn to use this system
very quickly. \\[5pt]

8 &
Ich fand das System sehr umständlich zu bedienen. &
I found the system very cumbersome to use. \\[5pt]

9 &
Ich fühlte mich sehr sicher im Umgang mit dem System. &
I felt very confident using the system. \\[5pt]

10 &
Ich musste eine Menge lernen, bevor ich mit diesem System
loslegen konnte. &
I needed to learn a lot of things before I could get going
with this system. \\

\bottomrule
\end{tabularx}
\end{center}

\subsection{Post-Task Additional Items}

\begin{center}
\begin{tabularx}{\textwidth}{@{}p{0.07\textwidth}YY@{}}
\toprule
\textbf{ID} & \textbf{German} & \textbf{English} \\
\midrule

11 &
Der Roboter half mir, meine Umgebung wahrzunehmen. &
The robot made me aware of the surroundings. \\[5pt]

12 &
Der Roboter verstand mich und gab klare und präzise Antworten. &
The robot understood me and gave clear and precise responses. \\[5pt]

13 &
Es war mir jederzeit klar, was der Roboter gerade tat. &
It was always clear to me what the robot was doing. \\[5pt]

14 &
Die vom Roboter gegebene physische Führung fühlte sich angenehm
an und war leicht zu befolgen. &
The physical guidance provided by the robot felt comfortable
and easy to follow. \\[5pt]

15 &
Ich habe mich mit dem System sehr sicher gefühlt. &
I felt very safe with the system. \\[5pt]

16 &
Ich habe dem System vertraut. &
I trusted the system. \\

\bottomrule
\end{tabularx}
\end{center}

\subsection{Open Feedback}

Item~17 invited an open-ended response and did not use the
numeric response scale.

\begin{center}
\begin{tabularx}{\textwidth}{@{}p{0.07\textwidth}YY@{}}
\toprule
\textbf{ID} & \textbf{German} & \textbf{English} \\
\midrule
17 & Kurzer Kommentar & Short comment \\
\bottomrule
\end{tabularx}
\end{center}

\subsection{Item Correspondence}

Pre-task expectations of confidence (0.1), safety (0.2),
and trust (0.3) correspond to post-task items 9, 15, and 16,
respectively.
Items 1--10 constitute the SUS;
items 11--16 are additional study-specific items.

\section{Supplementary Material 2: Everyday Mobility Aids}

This material accompanies the paper
\emph{A Quadrupedal Guide Robot for Multi-Floor Indoor Navigation
with Blind and Low-Vision Users}.
Table~\ref{tab:mobility-aids} summarizes the everyday mobility aids
reported by the 20 study participants.
Responses were translated from German and condensed while
preserving distinctions between cane types and context-dependent use.
These reports describe everyday practices, not aids used during
the robot-guided tasks.
An aid not mentioned in a response should not be interpreted
as an explicit report of non-use.

Seventeen participants reported using a white cane
(including long and identification canes), and four reported
using a guide dog.
Three reported both a cane and a guide dog.
Two reported using neither: one used a navigation app,
and one reported no mobility aid.

\begin{table*}[t]
  \caption{Self-reported everyday mobility aids.
  Participant identifiers follow the study records.
  ``White cane (type unspecified)'' preserves responses that
  did not distinguish a long cane from an identification cane.
  Identification cane translates the German term
  \emph{Signalstock}.}
  \Description{Everyday mobility aids reported by twenty
  participants. Seventeen reported a white cane, four a guide dog,
  and three both. Two reported neither a cane nor a guide dog.
  Individual rows describe cane type and any explicitly reported
  additional support or context-dependent use.}
  \label{tab:mobility-aids}
  \centering
  \small
  \renewcommand{\arraystretch}{1.18}
  \begin{tabularx}{\textwidth}{
    @{}
    p{0.08\textwidth}
    p{0.29\textwidth}
    Y
    @{}
  }
    \toprule
    \textbf{Participant} &
    \textbf{Reported cane or guide-dog use} &
    \textbf{Additional reported support or context} \\
    \midrule

    P01 &
    Guide dog &
    Explicitly reported not using a white cane. \\

    P02 &
    Long cane &
    --- \\

    P03 &
    Long cane; identification cane &
    Long cane in everyday use; identification cane when
    accompanied by an assisting person. \\

    P04 &
    White cane (type unspecified); guide dog &
    Human accompaniment also reported. \\

    P05 &
    White cane (type unspecified) &
    --- \\

    P06 &
    Long cane &
    --- \\

    P07 &
    Identification cane &
    Also reported asking others for assistance or information. \\

    P08 &
    Identification cane &
    Used in familiar environments; accompanied by a family
    member on first visits to unfamiliar environments.
    Also reported a high-visibility vest with a blindness
    symbol when hiking. \\

    P09 &
    Long cane &
    --- \\

    P10 &
    Long cane &
    Navigation apps and smart glasses for video assistance. \\

    P11 &
    Identification cane &
    --- \\

    P12 &
    Long cane &
    --- \\

    P13 &
    Long cane &
    Map app for orientation. \\

    P14 &
    Neither &
    Reported no mobility aid. \\

    P15 &
    Identification cane &
    --- \\

    P16 &
    Long cane; guide dog &
    Sometimes used human assistance. \\

    P17 &
    Long cane &
    --- \\

    P18 &
    Neither &
    Google Maps for orientation; explicitly reported using
    neither a long cane nor a guide dog. \\

    P19 &
    White cane (type unspecified); guide dog &
    Guide dog in the home area; cane when visiting large cities. \\

    P20 &
    Long cane &
    --- \\

    \bottomrule
  \end{tabularx}

  \vspace{4pt}
  \begin{minipage}{\textwidth}
    \footnotesize
    \textit{Note.}
    A dash indicates that no additional detail was recorded
    in the mobility-aid response.
    Categories are non-exclusive.
  \end{minipage}
\end{table*}

\end{document}
\endinput